\documentclass[sigconf, nonacm]{acmart}

\usepackage{textcase}
\makeatletter
\expandafter\def\expandafter\@secfont\expandafter{\@secfont\MakeTextUppercase}
\makeatother

\newcommand{\sys}{\mbox{\textsf{SQLAct}}}
\usepackage{pifont}
\usepackage{array}%
\newcommand{\cmark}{\ding{51}}
\newcommand{\xmark}{\ding{55}}

\usepackage{listings}
\definecolor{sqlkeyword}{HTML}{0033B3}
\definecolor{sqltype}{HTML}{00627A}
\definecolor{sqlfunction}{HTML}{7A3E9D}
\definecolor{sqlstring}{HTML}{A31515}
\definecolor{sqlcomment}{HTML}{5C6370}
\lstdefinelanguage{websql}{
  sensitive=true,
  morekeywords={SELECT, FROM, WHERE, AND, OR, NOT, IN, AS, JOIN, ON, USING, WITH, GROUP, BY, ORDER, LIMIT,
      OFFSET, HAVING, DISTINCT, UNION, ALL, INSERT, INTO, VALUES, UPDATE, SET, DELETE, CREATE, TABLE, PRIMARY,
      KEY, UNIQUE, REFERENCES, CHECK, DEFAULT, NULL, IS, LIKE, ILIKE, BETWEEN, EXISTS, CASE, WHEN, THEN, ELSE,
      END, LEFT, RIGHT, INNER, OUTER, ASC, DESC, RETURNING},
  morekeywords=[2]{TEXT, DOUBLE, INTEGER, BIGINT, BOOLEAN, DATE, DATETIME, TIMESTAMP, VARCHAR},
  morekeywords=[3]{SUM, COUNT, AVG, MIN, MAX, COALESCE, CAST, LOWER, UPPER, semantic_like, satisfy},
  morecomment=[l]{--},
  morestring=[b]',
}
\lstdefinestyle{sql}{
  language=websql,
  basicstyle=\ttfamily\small,
  keywordstyle=\color{sqlkeyword}\bfseries,
  keywordstyle=[2]\color{sqltype},
  keywordstyle=[3]\color{sqlfunction},
  stringstyle=\color{sqlstring},
  commentstyle=\color{sqlcomment},
  columns=fullflexible,
  keepspaces=true,
  showstringspaces=false,
  upquote=true,
  aboveskip=0pt,
  belowskip=0pt,
}

\newcommand{\stitle}[1]{\par\vskip 0.4em\noindent{\bf #1\/}}
\newcommand{\squishlist}{
  \begin{list}{$\bullet$}
    { \setlength{\itemsep}{1pt}
      \setlength{\parsep}{1pt}
      \setlength{\topsep}{2.5pt}
      \setlength{\partopsep}{0.5pt}
      \setlength{\leftmargin}{1em}
      \setlength{\labelwidth}{1em}
      \setlength{\labelsep}{0.6em}
    }
}
\newcommand{\squishend}{
  \end{list}
}
\newcounter{squishenumi}
\newcommand{\squishenum}{
  \begin{list}{(\arabic{squishenumi})}
    { \usecounter{squishenumi}
      \setlength{\itemsep}{1pt}
      \setlength{\parsep}{1pt}
      \setlength{\topsep}{2.5pt}
      \setlength{\partopsep}{0.5pt}
      \setlength{\leftmargin}{1.7em}
      \setlength{\labelwidth}{1.3em}
      \setlength{\labelsep}{0.4em}
    }
}
\newcommand{\squishenumend}{
  \end{list}
}

\newcommand{\floattrim}{\vspace{-8pt}}

\newcommand*\circled[1]{\ding{\numexpr201+#1\relax}}

\definecolor{wfUserFrame}{HTML}{8A6D3B}
\definecolor{wfAgentFrame}{HTML}{2A78D6}
\definecolor{wfEngineFrame}{HTML}{52514E}
\newcommand*\wfmark[1]{\leavevmode\begingroup\setlength{\fboxsep}{1.6pt}%
  \edef\wfmarkcolor{\ifnum#1=1 wfUserFrame\else\ifodd#1 wfEngineFrame\else wfAgentFrame\fi\fi}%
  \setbox0\hbox{\colorbox{\wfmarkcolor}{\color{white}\sffamily\bfseries\tiny #1}}%
  \raisebox{\dimexpr(\fontcharht\font`H-\ht0+\dp0)/2\relax}{\copy0}\endgroup}

\begin{document}
\title{SQLAct: SQL as the Action Space for Web Agents}

\settopmatter{authorsperrow=4}
\author{Renjie Liu}
\affiliation{%
  \institution{MIT CSAIL}
  \country{}
}
\email{renjie@csail.mit.edu}

\author{Jinkun Lin}
\authornote{While Jinkun Lin is currently employed by Meta, this work was performed while he was at NYU and Cornell University. Meta does not endorse the content.}
\affiliation{%
  \institution{Cornell University}
  \country{}
}
\email{jinkun.lin@nyu.edu}

\author{Ding Ding}
\affiliation{%
  \institution{New York University}
  \country{}
}
\email{dding@nyu.edu}

\author{Zhuohan Gu}
\affiliation{%
  \institution{MIT CSAIL}
  \country{}
}
\email{zgu15@mit.edu}

\author{Jinyang Li}
\affiliation{%
  \institution{New York University}
  \country{}
}
\email{jinyang@cs.nyu.edu}

\author{Michael Cafarella}
\affiliation{%
  \institution{MIT CSAIL}
  \country{}
}
\email{michjc@csail.mit.edu}

\author{Samuel Madden}
\affiliation{%
  \institution{MIT CSAIL}
  \country{}
}
\email{madden@csail.mit.edu}

\begin{abstract}
  LLM-based web agents carry out user tasks on websites through UI actions, code, site-specific tools, or compiled programs.
However, none of these action spaces is both \textit{expressive}, i.e., able to express almost any task that a website supports, and \textit{succinct}, i.e., the intent of a task easily maps onto a short sequence of actions.
As a result, existing agents either yield long trajectories or fail to express unseen tasks, leading to low success rates, high latency, and high cost.
Our key insight is that many websites are backed by databases, so the tasks on them are representable as SQL statements.
Based on this insight, we present \sys{}, a web agent paradigm whose action space is SQL.
\sys{} models a website as virtual web tables through a table spec, which binds SQL operations to the actions of the website and is generated automatically by a builder agent, once for each website.
At run time, the agent works in a loop whose only action is a SQL statement, and a web SQL engine executes each statement on the live website with query optimizations such as predicate pushdown, order pushdown, and incremental replay.
On all 1,344 tasks of WebArena and WebChoreArena with 5 LLMs, \sys{} forms a new Pareto frontier of success rate, cost, and latency.
With each model, it achieves the highest success rate on both benchmarks.
Overall, \sys{} beats the strongest baselines in success rate by up to 5.2 percentage points while running 2.5$\times$ to 3$\times$ faster at as little as 1/5 of the cost.
The source code is available at \url{https://github.com/Liu-rj/SQLAct}.

\end{abstract}

\maketitle

\pagestyle{plain}

\section{Introduction}
\label{sec:intro}

\begin{figure}[t]
  \centering
  \includegraphics[width=\linewidth]{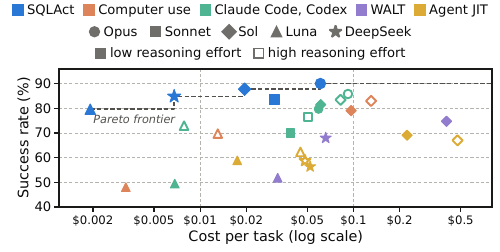}
  \floattrim
  \floattrim
  \caption{Success rate vs. cost over all 1,344 tasks of WebArena and WebChoreArena. \sys{} advances the Pareto frontier.}
  \Description{A scatter plot of success rate against cost per task on a log scale, over all tasks of WebArena and WebChoreArena together, for \sys{}, computer use, Claude Code, Codex, WALT, and agent JIT compilation with five models. The Pareto frontier consists only of \sys{} configurations.}
  \label{fig:pareto}
  \floattrim
\end{figure}

Large Language Model (LLM)-based web agents automatically carry out user tasks on websites, such as purchasing products, tracking orders and posting reviews~\cite{zhou2024webarena}.
A web task is often simple to  state, but requires many interactions with a set of  web pages to complete.
Consider a shopper who asks, ``How much did I spend on food in March 2023?''
Since no page directly shows the answer, an agent has to find the March orders in the order history, open each of them, look up which items are food, and add up their prices. It is challenging for a naively deployed LLM to navigate the right path over such a long trajectory of actions and to memorize all relevant information correctly. As a result, state of the art AI agents often fail on such complex tasks or incur very high token costs~\cite{zhou2024webarena, miyai2026webchorearena, he2024webvoyager}.

\begin{figure}[t]
  \small
  \begin{lstlisting}[style=sql]
SELECT SUM(i.total_price)
FROM   orders o
JOIN   order_product i USING (order_url)
JOIN   product_categories c USING (SKU)
WHERE  o.date >= DATE '2023-03-01'
  AND  o.date <  DATE '2023-04-01'
  AND  c.category = 'Grocery & Gourmet Food'
\end{lstlisting}
  \caption{SQL query for ``How much did I spend on food in March 2023?'' over the web tables of a shopping site.}
  \Description{A SQL query that joins the orders table with the order items and their product categories, filters on the order date and the category, and sums the item prices.}
  \label{fig:query}
  \floattrim
  \floattrim
\end{figure}

\begin{table*}[t]
  \caption{Existing families of web agents, and how they act on a website. An action space is \textit{expressive} if it can by itself express almost any task that a website supports, and \textit{succinct} if the intent of a task easily maps onto a short sequence of its actions.}
  \floattrim
  \label{tab:positioning}
  \small
  \begin{tabular}{@{}lccllll@{}}
    \toprule
    Agent Paradigm                                                                       & Expressive & Succinct & Action space       & Observation    & Site knowledge           & Site navigation       \\
    \midrule
    UI agents~\cite{yang2025agentoccam, zhang2025webpilot, wang2026colorbrowseragent}    & \cmark     & \xmark   & Click, type        & Webpage        & None or human tips       & Model, step by step   \\
    Coding agents~\cite{wang2024codeact, anthropic2026claudecode, openai2026codex}       & \cmark     & \xmark   & Shell, HTTP, files & Command output & Rediscovered per task    & Model, step by step   \\
    Tool agents~\cite{prabhu2026walt, song2025beyond, wang2025asi, zheng2025skillweaver} & \xmark     & \cmark   & Site-specific tool & Tool output    & Tools (procedural)       & Model, tool by tool   \\
    Compiled programs~\cite{winston2026jit, chen2026autorpa, piet2026compile}            & \xmark     & \cmark   & Program over tools & Program output & Tools (procedural)       & Model, in the program \\
    \sys{} (ours)                                                                        & \cmark     & \cmark   & SQL statement      & Result table   & Table spec (declarative) & SQL query engine      \\
    \bottomrule
  \end{tabular}
\end{table*}

\begin{figure*}[t]
  \centering
  \includegraphics[width=\textwidth]{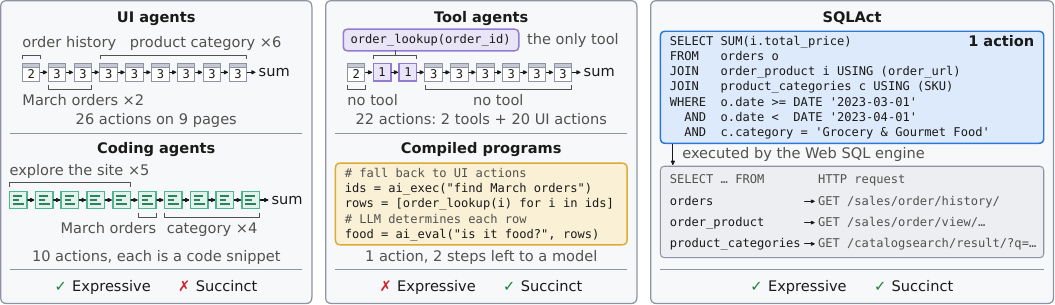}
  \floattrim
  \floattrim
  \caption{The action chains in each action space for the task ``How much did I spend on food in March 2023?''.}
  \Description{Three columns. In the first, a UI agent takes 26 actions on nine pages and a coding agent runs ten scripts; both are expressive but not succinct. In the second, a tool agent takes 22 actions, of which only two are tool calls, and a compiled program is one action that leaves two steps to a model; both are succinct but not expressive. In the third, SQLAct takes one action, a SQL statement that the Web SQL engine executes with one HTTP request template per web table; it is both expressive and succinct.}
  \label{fig:example}
  \floattrim
\end{figure*}

A large body of work has made agents better at such tasks, with approaches differing mainly in their action space (\autoref{tab:positioning}).
However, each of these prior techniques falls short in one of two ways: \textit{expressiveness}, i.e., whether the actions can express almost any task that a website supports, and \textit{succinctness}, i.e., whether the intent of a task easily maps onto a short sequence of actions.
\autoref{fig:example} gives a concrete example of how each approach maps a task to actions, and why each of them falls short on one of the two properties. We summarize these below:

\squishlist
\item{\it UI agents} operate the page as a person would, one click or keystroke at a time~\cite{yang2025agentoccam, zhang2025webpilot, wang2026colorbrowseragent}. They are expressive, as clicks and keystrokes can carry out any task on a site. However, they are not succinct: every page opened and every field filled is a separate action chosen by the model, which leads to \textit{long action trajectories}, and errors accumulate along the way~\cite{miyai2026webchorearena, wang2026colorbrowseragent}.

\item{\it Coding agents} replace the click with code, where a shell command or a script fetches and parses a whole page~\cite{wang2024codeact, anthropic2026claudecode, openai2026codex}. They are expressive as well, and a script can merge steps. However, they are not succinct either: by default, they know nothing about a site, work out how it is organized \textit{from scratch on every task}, and have to translate the task intent into low-level code by themselves.

\item{\it Tool agents} discover, or are given, site-specific function tools, and call them in place of raw actions~\cite{prabhu2026walt, song2025beyond, wang2025asi, zheng2025skillweaver}. They are succinct, as each tool has clear semantics. However, they are less expressive: most tools are extracted from action trajectories in a \textit{procedural} manner. Consequently, a tool tends to resemble the trajectory it was built from and often fails to capture new, unseen tasks. In \autoref{fig:example}, no tool lists the orders of a period or returns the category of an item, so the agent falls back to UI actions.

\item{\it Compiled programs} go one step further and turn a whole task into a program over such tools, with no further agent step at program runtime~\cite{winston2026jit, chen2026autorpa, piet2026compile}. They are more succinct than UI and coding agents, but they are essentially similar to tool agents and share their limitation: where no tool covers a step, the program has to fall back to UI actions or model calls, as in \autoref{fig:example}.

\squishend

\sys{} is our solution to these limitations.
Our key insight is that a web application is typically built on top of a database backend storing the application's data: its pages are views of that database, and the actions on a website result in updates to the database.
If an agent had access to this database view, operations on it would give it the expressive and succinct action space we are looking for.

We are not exposing the actual backing database behind a website, but instead proposing a {\it virtual database} in which the website is represented to an interacting agent as a collection of relational tables that expose the actions and data model of the user interface of the website.
For example, in a view of the store website as a database, the food-spending task is a single query: a join of the orders, their items, and the items' categories, with a filter and a sum, as shown in~\autoref{fig:query}.
Under this abstraction, questions are \texttt{SELECT} statements, and the actions that change a site are \texttt{INSERT}, \texttt{UPDATE}, and \texttt{DELETE} statements.
For example, placing an order inserts a row, and editing a profile updates an existing one.

Viewing the web like a database is not new.
For nearly three decades, research has modeled the web as tables and queried it declaratively, from documents and hyperlinks~\cite{mendelzon1997websql, goldman2000wsq} to autonomous sources behind wrappers~\cite{levy1996manifold, garciamolina1997tsimmis, haas1997garlic, yahoo2009yql}, and tables assembled from pages~\cite{cafarella2008webtables, hu2026sodium, huang2026web2bigtable}.
However, this line of work mainly retrieves information, and typically treats a web source as a single lookup, for example one request to a page returns the answer. Web tasks are more complicated in both their reads and their writes. A read spans many webpages, where the content of one page decides which pages to fetch next. A write is a multi-step interaction with the website. The data of the website changes along the way, and later steps depend on the effects of earlier ones. To our knowledge, the database view has not been taken to this setting.
Through benchmark analysis, we show that most of the tasks that websites support have such a formulation, as discussed in Section~\ref{sec:model:express}.

\stitle{SQLAct.} We argue that web tasks on database-backed websites are representable as SQL statements, and that SQL is an action space that is both expressive and succinct.
As a declarative abstraction, SQL separates what a web task asks for (the intent) from how the data is reached (the website's interface), just as databases did when they evolved from navigational to relational models~\cite{bachman1973navigator, codd1970relational, selinger1979access}.

\begin{figure}[t]
  \centering
  \includegraphics[width=\linewidth]{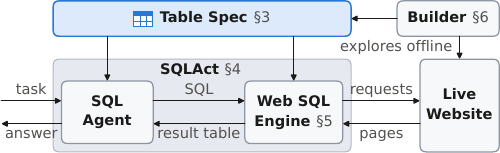}
  \caption{Overview of \sys{}.}
  \Description{A diagram with five boxes. In the top row, a builder generates the table spec and explores the live website offline. Below, a shaded area named SQLAct holds a SQL agent and a web SQL engine, and the live website stands to its right. One arrow goes from the table spec to the agent and one to the engine. The agent receives a task, sends SQL to the engine, receives result tables, and returns an answer. The engine sends requests to the website and receives pages; the agent does not touch the website. Section numbers mark where the paper describes the table spec, the builder, SQLAct and the engine.}
  \label{fig:overview}
  \floattrim
  \floattrim
\end{figure}

Based on this insight, we present \sys{}, a web agent paradigm whose action space is SQL. \autoref{fig:overview} gives an overview of the system.
\sys{} is guided by a \emph{table spec} (Section~\ref{sec:model}), which declares the data the site displays as (virtual) relational tables, and specifies how SQL statements over the tables map to actions on the website.
At runtime \sys{} works in a loop, as earlier agents do~\cite{yao2023react, wang2024codeact}, but its only actions are generating SQL statements over these tables, and its observations are the result tables from executing them (Section~\ref{sec:paradigm}).

While this addresses the question of expressiveness and succinctness, there are several challenges that remain:
\squishenum
\item \textit{A website publishes no schemas}: websites do not natively expose their tables, columns, or the requests that serve them. \sys{} therefore generates the table spec once for each site by automatically exploring the site offline (Section~\ref{sec:model:autogen}), without a person in the loop and without seeing the tasks that it will later serve.
\item \textit{A website does not natively support SQL queries}: it is accessed through HTTP requests and graphical operations on its pages, not through a query interface. \sys{} therefore needs a \textit{web SQL engine} (Section~\ref{sec:engine}), a SQL mapping layer that translates SQL into the site's requests, extracts the data from the webpages, and makes query processing over the live site efficient.
\item \textit{A query is written before the data is seen}: given the table spec, the agent can still write an incorrect query that does not match the site's data. For example, it may ask for a branch that does not exist or filter on a category that is spelled differently. As such, an agent loop (Section~\ref{sec:paradigm}) is necessary to correct and extend its queries against the site's live data.
\squishenumend

We implemented the web SQL engine, built an agentic loop, and evaluated \sys{} on 812 WebArena~\cite{zhou2024webarena} and 532 WebChoreArena~\cite{miyai2026webchorearena} tasks across 5 frontier LLMs.
We compared \sys{} against the leading industrial agents, Claude Code~\cite{anthropic2026claudecode}, Codex~\cite{openai2026codex}, and OpenAI's computer use~\cite{openai2026computeruse}, and WALT~\cite{prabhu2026walt} and agent JIT compilation~\cite{winston2026jit}, which are state of the art research techniques.
Our experiments show that \sys{} dominates existing methods, forming a  Pareto frontier of success rate, latency, and cost, as shown in \autoref{fig:pareto}.
In particular, compared with the strongest baseline on the same model, \sys{} improves the success rate of every model on both benchmarks by 2 to 18 percentage points, while running 2.5--9$\times$ faster at 1.5--13$\times$ lower cost.
Moreover, with DeepSeek-V4.1-Flash, \sys{} achieves success rates comparable to those of the strongest coding agents with GPT-6.1 Sol and Claude Opus-5.5, while running 2--3$\times$ faster at less than 1/10 of the cost.
With GPT-6 Luna, \sys{} comes within 3 points of the success rate of Claude Code with Opus-5.5 on WebArena, while running 2$\times$ faster at less than 1/40 of the cost.
Meanwhile, by introducing a SQL engine over websites, \sys{} opens the door to advanced query processing optimizations that further reduce latency and cost.

In summary, we make the following contributions:
\squishlist
\item We show that web tasks on database-backed websites are representable as SQL queries, and propose the table spec of a website.
\item We implement a web SQL engine that faithfully executes SQL on live websites, and apply classic query optimization techniques including predicate and order pushdown.
\item We propose \sys{}, a general agent loop whose only action is SQL and whose observations are result tables.
\item We evaluated \sys{} on all 812 WebArena and 532 WebChoreArena tasks, showing that \sys{} achieves a new Pareto frontier in accuracy, latency, and cost across 5 frontier LLMs.
\squishend

\section{Background and Motivation}\label{sec:background}

In this section, we first describe web tasks and the basic loop of a web agent.
We then categorize existing web agents into four families by their action space, and measure them on two benchmarks.
Finally, we analyze the results and discuss how they motivate \sys{}.

\subsection{Web Agents}
\label{sec:background:agents}

A \emph{web task} is a request in natural language that an agent carries out on one or more websites on a user's behalf.
Its outcome takes one of three forms: an answer returned to the user (``how much did I spend on food in March?''), a page left open in the browser (``show me my most recent order''), or a change to the site's state (``add this desk to my wish list'').
A web agent typically follows a simple ReAct~\cite{yao2023react} loop with a set of actions including click, type, scroll, and go back.
At every step the agent gives the model the previous steps and the current page, in the form of an accessibility tree~\cite{axtree}, HTML, or a screenshot, and the model answers with the next action or stops with an answer.
After each step the page changes, and the loop repeats until the model stops and returns the answer.
Later work has improved web agents along four dimensions (Section~\ref{sec:related}).

\subsection{Web Action Space and Its Properties}
\label{sec:background:action_space}

\begin{figure*}[t]
  \centering
  \includegraphics[width=\textwidth]{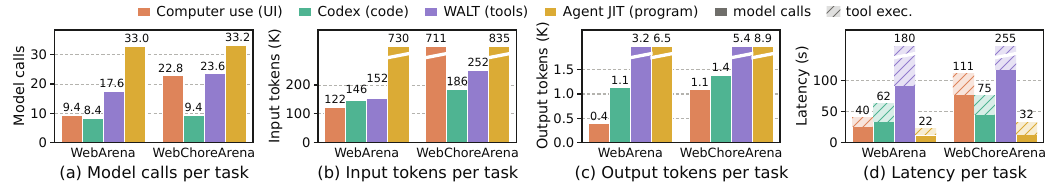}
  \caption{Statistics of representative agents on WebArena and WebChoreArena with GPT-6.1 Sol at low reasoning effort. (a) Agent steps of loop-based agents, or candidate programs for compiled programs. (b) Input tokens, including tool results and earlier steps. (c) Output tokens, including reasoning and tool calls. (d) Latency, split into model calls and tool execution.}
  \Description{Four bar charts that compare computer use, Codex, WALT, and agent JIT compilation on WebArena and WebChoreArena: the model calls per task, the input tokens per task, the output tokens per task, and the latency per task split into model calls and tool execution. Agent JIT compilation reads and writes the most, and WALT takes the most time.}
  \label{fig:breakdown}
  \floattrim
\end{figure*}

At the core of a web agent is its action space: the set of operations that the model can generate or choose from at every step.
Existing web agent paradigms can be categorized into four families by their action space: UI actions, code actions, tool actions, and compiled programs, as listed in \autoref{tab:positioning}.
The action space determines the granularity of the agent's trajectory, leading to different properties in \textit{expressiveness} and \textit{succinctness}.
We introduce each family below, and discuss its properties along with concrete experimental evidence shown in \autoref{fig:breakdown}.

\squishlist

\item \textit{UI actions:} UI agents~\cite{yang2025agentoccam, zhang2025webpilot, wang2026colorbrowseragent} act as a website user does: an action is one click, scroll, or text entry, and an observation is the resulting page after applying the action.
\item \textit{Code actions:} A coding agent~\cite{wang2024codeact, anthropic2026claudecode, openai2026codex} writes code as its action, and receives the output of the code execution as its observation. It typically takes a shell, HTTP requests, and a scriptable browser as available actions. The model can write a script that fetches several pages, parses them, and computes over the result, where loops and arithmetic run as code instead of in the model's context.
\item \textit{Tool actions:} Tool agents~\cite{song2025beyond, wang2025asi, zheng2025skillweaver, prabhu2026walt} are given, or discover, a set of site-specific tools, and invoke them to complete web tasks. Similar to code actions, a tool is a callable function that performs a site operation, such as searching or submitting a form, which allows the agent to perform multiple web operations in one step.
\item \textit{Compiled programs:} A step further, compiled-program agents~\cite{winston2026jit, chen2026autorpa, piet2026compile} have the model write a whole web task as a program over such a tool set, and then execute the program in one shot, which returns the answer without further agent steps.

\squishend

In~\autoref{fig:breakdown}, we analyzed the statistics and performance of four families of agents on two benchmarks: WebArena~\cite{zhou2024webarena} and WebChoreArena~\cite{miyai2026webchorearena}. Specifically, WebChoreArena uses the same websites as WebArena, but with more complex tasks featuring longer trajectories. We took OpenAI's computer tool~\cite{openai2026computeruse}, Codex~\cite{openai2026codex}, WALT~\cite{prabhu2026walt}, and agent JIT compilation~\cite{winston2026jit} as the representative UI, code, tool, and compiled program agents.

\stitle{Observation 1: no family wins on every metric.}
The computer use agent has long trajectories due to its fine-grained UI actions, especially on the long-horizon tasks of WebChoreArena.
Long trajectories result in a massive number of input tokens and high latency, and they drift the model's attention away from the main task, as shown by the low success rate in~\autoref{fig:pareto}.
Codex takes fewer steps by running loops inside a script, but it still needs around 10 calls per task, because it explores the website anew in every task.
WALT also yields many agent steps, although its tools are designed to be more succinct. This is because a tool repeats the action trajectory it was extracted from, and often fails to express new unseen tasks, as \autoref{fig:example} shows.
On failure, the tool agent frequently falls back to UI actions, which is inefficient and error-prone.
In contrast, Agent JIT is fast as it generates a program for the whole task in one shot. However, it makes about 33 calls with excessive input tokens, since it generates 32 candidates to be able to select the feasible and most efficient one.
Moreover, from the UI agent to compiled program, the number of output tokens gradually increases, because they generate more on each step from a click to a complete code program.

\stitle{Observation 2: every family lacks one of the two properties.}
From one family to the next, the action gets more coarse-grained and the agent loop generally takes fewer steps, i.e., the action space becomes more succinct.
For example, the task of \autoref{fig:example} takes the computer use agent 26 actions, Codex 10 scripts, and Agent JIT a single action, while the \texttt{order\_lookup} tool replaces the 3 UI actions that open an order.
However, succinctness comes at the cost of expressiveness, and no family offers both.
There are two reasons.
First, every action is an operation on the site's interface, so the agent needs to handle how every piece of data is reached, step by step or inside a program. This context accumulates over steps and distracts the agent from the main task.
Second, knowledge about a site is procedural. Notes, tools, and programs record how the site was operated in earlier trajectories, not what the site contains.
As a result, an action space becomes more succinct only by packaging the steps of these trajectories, which limits the tasks it can express.

\begin{figure*}[t]
  \small
  \begin{minipage}[c]{0.43\textwidth}
    \includegraphics[width=\linewidth]{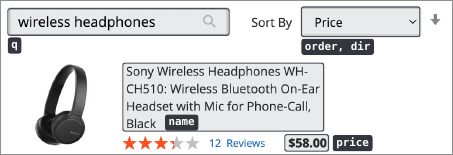}
  \end{minipage}\hfill
  \begin{minipage}[c]{0.55\textwidth}
    \begin{lstlisting}[style=sql]
CREATE TABLE products (page_url TEXT PRIMARY KEY, SKU TEXT UNIQUE,
  name TEXT UNIQUE, category TEXT, price DOUBLE);
  SELECT    GET /catalogsearch/result/    -- fixed entry url
    binding    name ILIKE '%$v%'  ->  q=$v
    binding    ORDER BY $col $dir ->  order=$col&dir=$dir
    extract    script: extract_products(page)
  INSERT, UPDATE, DELETE    None    -- read-only
\end{lstlisting}
  \end{minipage}

  \vspace{6pt}
  \begin{minipage}[c]{0.43\textwidth}
    \includegraphics[width=\linewidth]{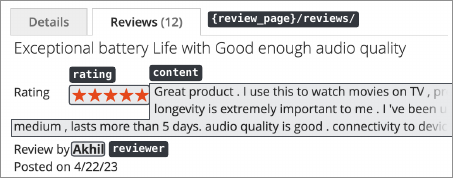}
  \end{minipage}\hfill
  \begin{minipage}[c]{0.55\textwidth}
    \begin{lstlisting}[style=sql]
CREATE TABLE product_review (review_page TEXT REFERENCES
  products(page_url), reviewer TEXT, rating INTEGER, content TEXT);
  SELECT    GET {review_page}/reviews/    -- template entry url
    binding    None    -- no read parameters
    extract    script: extract_reviews(page)
  INSERT    script: submit_review(site, rows) -> True/False
  UPDATE    None    -- no update operation
  DELETE    script: delete_review(site, rows) -> True/False
\end{lstlisting}
  \end{minipage}
  \caption{Example table spec snippet of a shopping website, next to parts of the webpages it describes.}
  \Description{Two rows. Each row shows parts of a page of a shopping website on the left and, on the right, the CREATE TABLE statement and the action bindings of the web table that describes the page. The first row has the search box, the sort control and one product of the search results page, next to the products table. The second row has the tabs and one review of a product's reviews page, next to the product review table. Dark tags on the page parts carry the names of the columns and request parameters.}
  \label{fig:spec}
  \floattrim
\end{figure*}

\stitle{Motivation: finding the right granularity.}
The above observations suggest that the action spaces of existing families are not inherent in the tasks.
UI agents and coding agents must handle too much detail of how a single action is performed.
Tool agents and compiled programs abstract away this implementation detail to some extent but fail to generalize well.
A primary reason is that they have no principled way to choose the granularity of the tools.
Inducing tools from a chain of actions of length $n$ can be viewed as extracting consecutive subchains from it.
As such, the number of possible tools is $n + (n-1) + \dots + 1 = n(n+1)/2$: $n$ subchains of a single action, $n-1$ of two actions, and so on up to the whole chain.
Which of these candidates stay useful depends on the website, and existing methods have no good way to find out.
This motivates us to look for a principled way to decide what should be discovered and at what granularity.
Our answer is the data model of the website.
SQL over its tables acts as a site-specific language for the agent, derived from the site itself instead of from past trajectories.

\section{Web Tasks as SQL Queries}
\label{sec:model}

In this section, we first introduce how we model a website as virtual tables through a \textit{table spec}.
Then, we explain how SQL queries and updates are mapped to operations on the website. Lastly, we discuss why SQL is an expressive declarative abstraction for web tasks.

\subsection{Web Tables and the Table Spec}
\label{sec:model:spec}

We model a website as a set of \emph{web tables}, each of which is a virtual view over the live data of the website.
The rows of a web table are the records that the website displays, such as the rows of a listing or the fields of a detail page, and its columns are the attributes of these records.
A web table contains no data permanently; its rows are fetched on demand through its \textit{action bindings}, which translate SQL clauses into concrete web actions.
The web tables and their action bindings form the \emph{table spec}, which we define as follows.

\begin{definition}[Table spec]
  \label{def:spec}
  The \emph{table spec} of a website is a set $S = \{(R_1, B_1), \ldots, (R_m, B_m)\}$.
  Each $R_i$ is a virtual \emph{web table} schema $R_i(A_1{:}\tau_1, \ldots, A_n{:}\tau_n)$, where $A_j$ is a column and $\tau_j$ is its type.
  Each $B_i = (\texttt{SELECT}, \texttt{INSERT}, \texttt{UPDATE}, \texttt{DELETE})$ holds the \emph{action bindings} of $R_i$.
  The \texttt{SELECT} binding is a triple $(u, P, e)$: $u$ is the entry URL template over columns of $R_i$; $P$ is a set of parameter bindings, each of which maps a \texttt{WHERE} or \texttt{ORDER BY} clause template to request parameters; and $e$ is a script that extracts rows of $R_i$ from the response.
  Each write binding is a script that performs the operation and returns, for each row, whether the website confirmed it.
\end{definition}

A table spec is written as a JSON document that holds, for each web table, a \texttt{CREATE TABLE} statement followed by its action bindings as key-value fields.
It is built once for each site (Section~\ref{sec:model:autogen}) and shared by every task and every model.
\autoref{fig:spec} shows a table spec snippet for a shopping website along with its real webpages, and we walk through its two parts in the following.

\stitle{Web table schema.}
The web table is a relational schema in ordinary Data Definition Language (DDL), and serves as the logical representation of the website's data model.
Each table has typed columns, and declares the primary key, foreign keys, uniqueness constraints, and value domains that can be observed and verified on the website.
Typically the primary key of a web table is a webpage URL, indicating how to reach the page that lists the column values of a row record, and foreign keys could also be webpage URLs to link the pages that are related. For example, in~\autoref{fig:spec}, the primary key of the \texttt{products} table is the product's page URL, and the foreign key of the \texttt{product\_review} table is the base review page URL that links to the same product's page.
When a primary or foreign key is not a webpage URL, it is usually a value that the query engine fills into a URL template to reach the page. For example, the product SKU that the query in~\autoref{fig:query} binds for the \texttt{product\_categories} table is a non-URL foreign key, and is filled into \texttt{/catalogsearch/result/?q=\{SKU\}} to land on the page.

\stitle{Action bindings.}
For every web table, the action bindings list the SQL operations that the website supports, and tie each to its concrete action implementation.
As shown in~\autoref{fig:spec}, for reads, the \texttt{SELECT} binding of a table names the request that returns the webpage or JSON records containing its rows.
For example, the \texttt{products} table is read through a fixed request to the search page of the site, while the \texttt{product\_review} table is read through a template request that fills in the base review page URL of a product.
When a SQL operation is supported to further filter or sort the rows, the binding also states which request parameters correspond to which SQL predicates and orderings.
For instance, the \texttt{name} filtering of the \texttt{products} table is supported by the \texttt{q} parameter of the search page, and the \texttt{ORDER BY} clause is supported by the \texttt{order} and \texttt{dir} parameters.
After the read request is issued, a static script declared in the extract field is triggered to parse the webpage or JSON response and extract the desired rows and columns.
SQL operations not supported by the website, such as filtering on the \texttt{product\_review} table, are then performed locally on the fetched rows, to be discussed in Section~\ref{sec:engine:exec_model}.
Finally, every \texttt{SELECT} query returns a local table to be consumed by subsequent SQL statements.

For writes, the action bindings declare the \texttt{INSERT}, \texttt{UPDATE}, and \texttt{DELETE} operations that the website supports on a table, each with a short script that submits the form or sends the requests that perform it. For example, posting a review inserts a row into \texttt{product\_review} through the \texttt{submit\_review} script. Since a write operation modifies the website's state, the script also checks if the data modification is valid and correct against the site after sending the request, and returns one receipt per row, namely \texttt{True} or \texttt{False}, which states whether the change was confirmed on the site. A table that declares no write operation, such as \texttt{products}, is read-only. The web SQL engine follows these bindings to execute a statement, so the agent only writes SQL and never issues a request itself.

\stitle{Declarative site knowledge.}
A table spec is organized by the data of the website.
Its tables state what data the website holds, and its bindings state which operations the website supports and how to perform them.
No part of it describes how a specific task was solved.
This is what separates the table spec from the procedural knowledge of existing agents as discussed in Section~\ref{sec:background:action_space}.
A tool records one specific way of using a site, while a table spec describes the site itself and serves every query over its tables.
For example, the \texttt{order\_lookup} tool opens one order given its number, while the \texttt{orders} table serves any query over orders, such as that of \autoref{fig:query}.

\subsection{Expressiveness of the Table Spec}
\label{sec:model:express}

To analyze the expressiveness of our web tables on real web tasks, we investigated the SQL statement patterns over all tasks in WebArena and WebChoreArena.
\autoref{tab:shapes} classifies the generated SQL statements for all tasks across 5 categories.
Results show that 96.2\% of the WebArena tasks and 99.8\% of the WebChoreArena tasks can be expressed by standard SQL statements, including both reads and writes, over one or multiple web tables. Among them, 126 and 389 tasks compute an aggregate, which a step-by-step UI agent would have to accumulate in its own context.
The tasks that span two websites, 48 and 65 of them, need no special treatment, because our table spec format allows us to easily append one website's web table schema and action bindings after another for a cross-site web task.
The SQL statements of 24 WebArena tasks name no web table.
This happens when the site addresses directly what they ask for, such as the result page of a search, so the statement simply returns the URL of that page. For example, the statement for the task ``Search for `usb wifi'\,'' is ``\texttt{SELECT \textquotesingle{}http://shopping/\allowbreak{}catalogsearch/\allowbreak{}result/\allowbreak{}?q=usb\%20wifi\textquotesingle{} AS page\_url;}''.
We treat them as ordinary queries, executed and delivered like any other SQL statement.

\stitle{Infeasible tasks and interpretability.}
Users also ask for things that a website cannot do, or for records that do not exist.
For example, changing the delivery address of an order that was already placed is not supported by the website, and asking about a non-existent order on a specific date yields no result.
By our inspection, WebArena and WebChoreArena together contain 8 tasks with no valid web operation and 30 with no matching records.
For them, previous step-by-step agents can only stop after exploring the website or reaching the step limit, with no insight into why a task failed.
In contrast, with our table spec, these tasks are observable in two ways.
First, if a task is \emph{not expressible}, no SQL statement over the schema can state it, because the site has no such data or operation. For instance, no statement can be built for changing the address of a placed order, as the action bindings have no update.
Second, if a task is \emph{expressible but returns empty}, a SQL statement exists, but the site holds no matching data and the web SQL engine returns an empty table, as for querying a non-existent order.
In our experiment, \sys{} reported 8 tasks as not expressible, 6 of which are among the 8 tasks with no valid web operation, and returned empty tables for 25 of the 30 tasks, which aligns well with the real numbers of both kinds.
This shows that our table spec also gives an interpretable signal for why a task cannot be completed, and for whether the task itself needs to be corrected or improved.

\begin{table}[t]
  \caption{SQL statement patterns on WebArena (WA) and WebChoreArena (WCA) tasks.}
  \label{tab:shapes}
  \small
  \begin{tabular}{lrr}
    \toprule
    SQL statement patterns                                    & WA  & WCA \\
    \midrule
    Read over one web table                                   & 208 & 162 \\
    Read over several web tables                              & 195 & 277 \\
    Write (\texttt{INSERT}, \texttt{UPDATE}, \texttt{DELETE}) & 378 & 92  \\
    Query without a web table                                 & 24  & 0   \\
    No SQL statement                                          & 7   & 1   \\
    \midrule
    Aggregates or groups                                      & 126 & 389 \\
    Spans two websites                                        & 48  & 65  \\
    Returns empty table                                       & 22  & 3   \\
    \bottomrule
  \end{tabular}
  \floattrim
\end{table}

\section{The \sys{} Paradigm}
\label{sec:paradigm}

\begin{figure*}[t]
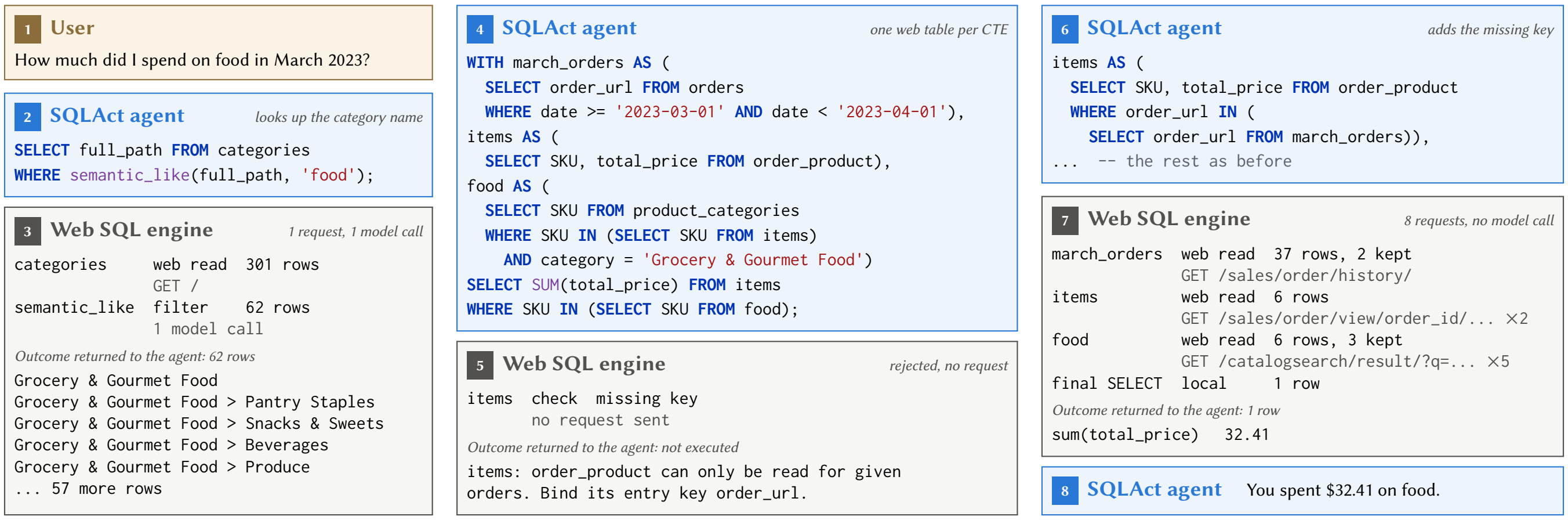

  \centering
  \definecolor{wfUserFrame}{HTML}{8A6D3B}
\definecolor{wfUserBack}{HTML}{FBF4E6}
\definecolor{wfAgentFrame}{HTML}{2A78D6}
\definecolor{wfAgentBack}{HTML}{EDF4FC}
\definecolor{wfEngineFrame}{HTML}{52514E}
\definecolor{wfEngineBack}{HTML}{F6F6F4}
\definecolor{wfNote}{HTML}{52514E}

\lstdefinestyle{wfsql}{
  style=sql,
  basicstyle=\ttfamily\scriptsize,
}

\newcommand{\wfhead}[3]{\colorbox{#1}{\color{white}\sffamily\bfseries\tiny #2}\hspace{3pt}%
  {\sffamily\bfseries\footnotesize\color{#1}#3}}
\newsavebox{\wfsavebox}
\newcommand{\wfframecolor}{black}
\newcommand{\wfbackcolor}{white}
\newenvironment{wfbox}[5]{%
  \renewcommand{\wfframecolor}{#1}\renewcommand{\wfbackcolor}{#2}%
  \begin{lrbox}{\wfsavebox}%
  \begin{minipage}[t]{\dimexpr\linewidth-2\fboxsep-2\fboxrule\relax}%
  \raggedright\scriptsize
  \wfhead{#1}{#3}{#4}\hfill{\sffamily\itshape\tiny\color{wfNote}#5}\par\vspace{2pt}%
}{%
  \end{minipage}%
  \end{lrbox}%
  \noindent\fcolorbox{\wfframecolor}{\wfbackcolor}{\usebox{\wfsavebox}}\par\vspace{3pt}%
}
\newcommand{\wftext}[1]{{\sffamily\scriptsize #1}\par}
\newcommand{\wflabel}[1]{\vspace{2pt}{\sffamily\itshape\tiny\color{wfNote}#1}\par\vspace{1pt}}
\newcommand{\wfstep}[3]{#1 & #2 & #3 \\}
\newcommand{\wfrequest}[1]{& \multicolumn{2}{@{}l@{}}{\color{wfNote}#1} \\}

\newsavebox{\wfUA}\newsavebox{\wfUB}\newsavebox{\wfUC}
\newsavebox{\wfLA}\newsavebox{\wfLB}\newsavebox{\wfLC}
\newlength{\wfWA}\newlength{\wfWB}\newlength{\wfWC}
\newsavebox{\wfcolbox}
\newlength{\wfdepth}
\newlength{\wfextra}
\newcommand{\wfcol}{A}
\newenvironment{wfupper}[2]{%
  \renewcommand{\wfcol}{#1}%
  \global\expandafter\setlength\csname wfW#1\endcsname{#2}%
  \begin{lrbox}{\csname wfU#1\endcsname}%
  \begin{minipage}[t]{#2}%
}{%
  \end{minipage}%
  \end{lrbox}%
  \global\setbox\csname wfU\wfcol\endcsname=\box\csname wfU\wfcol\endcsname
}
\newenvironment{wflast}[6]{%
  \renewcommand{\wfcol}{#1}%
  \expandafter\gdef\csname wfF#1\endcsname{#2}\expandafter\gdef\csname wfK#1\endcsname{#3}%
  \begin{lrbox}{\csname wfL#1\endcsname}%
  \begin{minipage}[t]{\dimexpr\csname wfW#1\endcsname-2\fboxsep-2\fboxrule\relax}%
  \raggedright\scriptsize
  \wfhead{#2}{#4}{#5}\hfill{\sffamily\itshape\tiny\color{wfNote}#6}\par\vspace{2pt}%
}{%
  \end{minipage}%
  \end{lrbox}%
  \global\setbox\csname wfL\wfcol\endcsname=\box\csname wfL\wfcol\endcsname
}
\newcommand{\wflastline}[6]{%
  \expandafter\gdef\csname wfF#1\endcsname{#2}\expandafter\gdef\csname wfK#1\endcsname{#3}%
  \global\expandafter\sbox\csname wfL#1\endcsname{%
    \begin{minipage}[t]{\dimexpr\csname wfW#1\endcsname-2\fboxsep-2\fboxrule\relax}%
      \wfhead{#2}{#4}{#5}\hspace{8pt}{\sffamily\scriptsize #6}%
    \end{minipage}}}
\newcommand{\wfbuild}[1]{%
  \setbox\wfcolbox=\vtop{\offinterlineskip
    \hbox{\usebox{\csname wfU#1\endcsname}}%
    \hbox{\fcolorbox{\csname wfF#1\endcsname}{\csname wfK#1\endcsname}{%
      \vbox{\hbox{\usebox{\csname wfL#1\endcsname}}\vskip\wfextra}}}}}
\newcommand{\wfmeasure}[1]{\setlength{\wfextra}{0pt}\wfbuild{#1}%
  \ifdim\dp\wfcolbox>\wfdepth \setlength{\wfdepth}{\dp\wfcolbox}\fi}
\newcommand{\wfprint}[1]{\setlength{\wfextra}{0pt}\wfbuild{#1}%
  \setlength{\wfextra}{\dimexpr\wfdepth-\dp\wfcolbox\relax}\wfbuild{#1}\usebox{\wfcolbox}}
\newcommand{\wfoutput}{%
  \setlength{\wfdepth}{0pt}\wfmeasure{A}\wfmeasure{B}\wfmeasure{C}%
  \noindent\wfprint{A}\hfill\wfprint{B}\hfill\wfprint{C}}

\setlength{\fboxsep}{3pt}%
\begin{wfupper}{A}{0.275\linewidth}
  \begin{wfbox}{wfUserFrame}{wfUserBack}{1}{User}{}
    \wftext{How much did I spend on food in March 2023?}
  \end{wfbox}
  \begin{wfbox}{wfAgentFrame}{wfAgentBack}{2}{\sys{} agent}{looks up the category name}
\begin{lstlisting}[style=wfsql]
SELECT full_path FROM categories
WHERE semantic_like(full_path, 'food');
\end{lstlisting}
  \end{wfbox}
\end{wfupper}
\begin{wflast}{A}{wfEngineFrame}{wfEngineBack}{3}{Web SQL engine}{1 request, 1 model call}
    {\ttfamily\scriptsize
    \begin{tabular}{@{}l@{\hspace{6pt}}l@{\hspace{6pt}}l@{}}
      \wfstep{categories}{web read}{301 rows}
      \wfrequest{GET /}
      \wfstep{semantic\_like}{filter}{62 rows}
      \wfrequest{1 model call}
    \end{tabular}}\par
    \wflabel{Outcome returned to the agent: 62 rows}
    {\ttfamily\scriptsize
    \begin{tabular}{@{}l@{}}
      Grocery \& Gourmet Food                     \\
      Grocery \& Gourmet Food > Pantry Staples    \\
      Grocery \& Gourmet Food > Snacks \& Sweets  \\
      Grocery \& Gourmet Food > Beverages         \\
      Grocery \& Gourmet Food > Produce           \\
      ... 57 more rows                            \\
    \end{tabular}}\par
\end{wflast}
\begin{wfupper}{B}{0.36\linewidth}
  \begin{wfbox}{wfAgentFrame}{wfAgentBack}{4}{\sys{} agent}{one web table per CTE}
\begin{lstlisting}[style=wfsql]
WITH march_orders AS (
  SELECT order_url FROM orders
  WHERE date >= '2023-03-01' AND date < '2023-04-01'),
items AS (
  SELECT SKU, total_price FROM order_product),
food AS (
  SELECT SKU FROM product_categories
  WHERE SKU IN (SELECT SKU FROM items)
    AND category = 'Grocery & Gourmet Food')
SELECT SUM(total_price) FROM items
WHERE SKU IN (SELECT SKU FROM food);
\end{lstlisting}
  \end{wfbox}
\end{wfupper}
\begin{wflast}{B}{wfEngineFrame}{wfEngineBack}{5}{Web SQL engine}{rejected, no request}
    {\ttfamily\scriptsize
    \begin{tabular}{@{}l@{\hspace{6pt}}l@{\hspace{6pt}}l@{}}
      \wfstep{items}{check}{missing key}
      \wfrequest{no request sent}
    \end{tabular}}\par
    \wflabel{Outcome returned to the agent: not executed}
    {\ttfamily\scriptsize
    \begin{tabular}{@{}l@{}}
      items: order\_product can only be read for given    \\
      orders. Bind its entry key order\_url.             \\
    \end{tabular}}\par
\end{wflast}
\begin{wfupper}{C}{0.335\linewidth}
  \begin{wfbox}{wfAgentFrame}{wfAgentBack}{6}{\sys{} agent}{adds the missing key}
\begin{lstlisting}[style=wfsql]
items AS (
  SELECT SKU, total_price FROM order_product
  WHERE order_url IN (
    SELECT order_url FROM march_orders)),
...  -- the rest as before
\end{lstlisting}
  \end{wfbox}
  \begin{wfbox}{wfEngineFrame}{wfEngineBack}{7}{Web SQL engine}{8 requests, no model call}
    {\ttfamily\scriptsize
    \begin{tabular}{@{}l@{\hspace{6pt}}l@{\hspace{6pt}}l@{}}
      \wfstep{march\_orders}{web read}{37 rows, 2 kept}
      \wfrequest{GET /sales/order/history/}
      \wfstep{items}{web read}{6 rows}
      \wfrequest{GET /sales/order/view/order\_id/... $\times$2}
      \wfstep{food}{web read}{6 rows, 3 kept}
      \wfrequest{GET /catalogsearch/result/?q=... $\times$5}
      \wfstep{final SELECT}{local}{1 row}
    \end{tabular}}\par
    \wflabel{Outcome returned to the agent: 1 row}
    {\ttfamily\scriptsize
    \begin{tabular}{@{}l@{\hspace{8pt}}l@{}}
      sum(total\_price) & 32.41 \\
    \end{tabular}}\par
  \end{wfbox}
\end{wfupper}
\wflastline{C}{wfAgentFrame}{wfAgentBack}{8}{\sys{} agent}{You spent \$32.41 on food.}
\wfoutput

  \caption{An example of the \sys{} agent loop. Each CTE reads one web table, and the final \texttt{SELECT} runs locally.}
  \Description{Eight boxes that follow one task. The user asks how much they spent on food in March 2023. The agent sends a SQL statement that searches the site's categories, and the engine reads the category list with one request and returns sixty-two rows. The agent sends a statement with three common table expressions over orders, order items and item categories, in which the order items are read without their key. The engine rejects it without sending a request and names the missing key. The agent adds the key, the engine executes the three web reads with eight requests and computes the sum locally, and the agent ends the task with the amount.}
  \label{fig:workflow}
  \floattrim
\end{figure*}

As shown in \autoref{fig:overview}, \sys{} works as a loop between two components, a SQL agent and a web SQL engine.
In every turn, the agent sends a SQL statement over the web tables, and the web SQL engine executes it on the live website. The outcome is returned to the agent, which then either sends another statement or ends the task with an answer.
In the following, we walk through this loop with \autoref{fig:workflow} using the food-spending task of \autoref{fig:query}.

\wfmark{1} Given the user task ``How much did I spend on food in March 2023?'', the agent sees the table spec of the shopping site and is asked to generate a full SQL statement to complete the task.
\wfmark{2} However, it does not know the exact category name for ``food'' on the website, so it generates a short statement that searches the \texttt{categories} table with a semantic predicate.
\wfmark{3} The web SQL engine receives this SQL query and reads the category list with a single request, evaluates the predicate over its 301 rows with one model call, and returns the 62 matching rows, from which the agent learns that the category is named ``Grocery \& Gourmet Food''.
\wfmark{4} Then, the agent is able to write a complete SQL statement that directly answers the task.
Different from the query in \autoref{fig:query}, this statement is written in the executable form of the web SQL engine (Section~\ref{sec:engine:statement}), where every web table is read in a common table expression (CTE) of its own, and the final filter and sum are computed over the results of these CTEs.
\wfmark{5} However, in this SQL statement, the \texttt{items} CTE reads the \texttt{order\_product} table without stating which orders to read.
This conflicts with the table spec as the site only lists items of one order on a specific order detail page.
The engine checks the statement against the table spec, rejects it before sending any request, and outputs the error.
\wfmark{6} The agent then adds the missing key to the \texttt{items} CTE, and sends it again to the engine. \wfmark{7} The engine executes the revised statement, reads 8 different webpages, computes the sum locally, and returns the correct result as a table.
\wfmark{8} Finally, the agent sees the result table and ends the task with the amount.

\stitle{Spec self-refinement on failure.}
When a task cannot be expressed as a SQL statement over the table spec, the agent is further prompted to determine where the gap lies. It could be in the table spec, which may lack a table or a column that the website does have, or in the task itself, which may ask for something that the website does not offer.
The agent determines this by inspecting the website directly with shell tools.
If the gap lies in the table spec, the agent further refines the table spec on demand, so that the task can then be expressed over it; otherwise, it reports the task as infeasible (Section~\ref{sec:model:express}).
We demonstrate this mechanism in Section~\ref{sec:eval}.

\section{Web SQL Engine}
\label{sec:engine}

In this section, we first show how to translate a SQL statement into the executable format. Then we present how the engine executes a statement on a live site under a materialization model with local replay. Lastly, we discuss how it optimizes reads over web tables.

\subsection{Executable Statement}
\label{sec:engine:statement}

Though expressed in standard SQL, not every random statement over web tables can be executed like one over stored tables, because every web table has to be fetched from the website through its own binding, and joins between web tables are not natively supported on the websites.
Therefore, the engine regulates the form of a valid input SQL statement with one simple rule: a SQL statement should be composed of a series of CTEs, with each CTE querying exactly one web table in its \texttt{FROM} clause. Under this rule, a table filtered by keys from another web table, for example joins, receives the key values through an \texttt{IN} subquery over an earlier CTE. The joins, aggregates, and set operations appear locally over the results of earlier CTEs.
Step 4 of \autoref{fig:workflow} shows the SQL statement of \autoref{fig:query} in the executable form.
The executable form is typically longer, but the agent does not have to write it from scratch.
Instead, it is prompted to generate a free-form short SQL statement as in \autoref{fig:query} and rewrite it into the executable form.
A rewrite may change how a statement reads the website, but not which rows, values, or order its result has, as operations not in each CTE can always be applied over their result local tables.
Meanwhile, a free-form statement over one web table is already executable, as at step 2 of \autoref{fig:workflow}.

\stitle{Checks before execution.}
Before executing a statement, the engine parses it using SQLGlot~\cite{mao2026sqlglot}, resolves every table and column against the table spec, and classifies each CTE and the main statement after them as a web read, a local step, or a web write.
It rejects a statement that it cannot execute faithfully, such as a read that joins two web tables, a read that lacks its entry key, or a write to a table that does not have write bindings.
The engine also compares the rewritten statement with the original one, and rejects a rewrite which changes the semantics of a statement, e.g., a condition whose literal has disappeared or a reversed ordering.
In our experiments, this check rejected the rewrite in 15 of the 812 WebArena tasks.
The reasons are returned before any request is sent, and the agent fixes the statement in the next turn, as in steps 5 and 6 of \autoref{fig:workflow}.

\subsection{Materialization Execution Model}
\label{sec:engine:exec_model}

We implement the web SQL engine following the materialization model of query processing. Specifically, it executes a statement CTE by CTE, and materializes the complete result of each CTE as a table before the next one starts.
Every materialized CTE result is registered in DuckDB~\cite{raasveldt2019duckdb} under the name of the CTE, and a later CTE sees the earlier results as local tables.
A read whose filter depends on an earlier CTE obtains its keys by running its \texttt{IN} subquery over these local tables, which amounts to a bind join~\cite{haas1997garlic}.
For example, in \autoref{fig:workflow}, the \texttt{items} are fetched only for the two rows from the \texttt{march\_orders} table, and the \texttt{food} only for six rows from the \texttt{items} table.
A CTE over a web table runs in three phases.
(i) \emph{planning}: the engine matches the conditions of the \texttt{WHERE} and \texttt{ORDER BY} clause against the \texttt{SELECT} action bindings of the table. A condition either fixes an entry URL, matches a parameter binding, or is left as a residual condition not supported by the binding, and an \texttt{IN} list expands into one request per value.
(ii) \emph{acquisition}: the engine issues the requests, extracts the rows as the binding describes, and casts each value to the type of its column. The result of this phase is a set of \emph{candidate rows}.
(iii) \emph{local replay}: the engine evaluates the whole CTE itself again locally, with its complete \texttt{WHERE}, \texttt{ORDER BY}, and \texttt{LIMIT} clauses, over the candidate rows in DuckDB.

\stitle{Local replay.}
Not every SQL clause is supported by actions on the website. For example, the order history page of the shopping website has no operation to select orders of a date range, which the \texttt{WHERE} clause on the \texttt{date} column asks for in step 4 of \autoref{fig:workflow}.
Moreover, some operations on the website may not strictly follow the semantics of their bound SQL clauses. For instance, a product name filter via the search box for ``\texttt{name ILIKE \textquotesingle{}\%sony headphones\%\textquotesingle{}}'' could include headphones of other brands.
As such, we need to replay all SQL clauses in a CTE locally over the results extracted from the websites, which makes the result of a read independent of how precisely a website filters.
This is done by storing the acquisition results in a temporary local table registered in DuckDB, and running the original web SQL query over it with the \texttt{FROM} table replaced.
For example, in step 7 of \autoref{fig:workflow}, as the order history cannot be filtered by date, the engine fetches all 37 orders while the replay keeps the two orders of March.
As the replay runs in one local engine, comparisons, sorting, and aggregates follow standard SQL on every website, however the website itself filters and sorts.

\stitle{Why materialization?}
Relational database systems also adopt other execution models, such as the iterator model of Volcano~\cite{graefe1994volcano}, where operators pull rows from each other one at a time, and the vectorized model~\cite{boncz2005monetdbx100}, where they exchange batches of rows.
These models can be more efficient since rows are streamed through a query, e.g., a scan can stop as soon as its consumer has received enough rows.
Nevertheless, we choose materialization as the starting point of the web SQL engine, because it makes every intermediate result a typed and inspectable table and makes the local replay exact.
We recover a part of this efficiency by bounding a web read before it is materialized (Section~\ref{sec:engine:opt}), and leave the integration of other execution models for future work.

\subsection{Query Optimization over Web Tables}
\label{sec:engine:opt}

Executing a SQL statement over web tables naively can be inefficient, since even a simple \texttt{SELECT} statement may page through thousands of webpages to obtain a full table.
As the dominant cost of a read is the number of pages it fetches, we apply query optimizations that reduce this number while preserving the result.

\stitle{Predicate pushdown.}
The simplest way to execute a SQL statement over a web table is to first fetch all of its rows from the website, and then apply the SQL clauses locally.
However, fetching all rows is often impractical.
For example, the shopping website in WebArena lists about 100,000 products across 2,800 pages, which takes a long time to fetch and yields a huge table.
Therefore, the engine pushes the conditions of a statement down to the website. The predicates are matched against the parameter bindings of the web table, and sent to the website as request parameters, so that the website itself narrows down the pages to fetch.
For instance, a condition on the name of a product is sent as the search parameter \texttt{q} in \autoref{fig:spec}, and a condition on its category fetches products only of that category.
Since the local replay evaluates every condition again, pushing a predicate down preserves the query result as long as the site filter returns every row that satisfies the pushed-down predicate.

\stitle{Order pushdown and early termination.}
Many tasks ask for the top rows of an ordering, e.g., the latest order, the cheapest product, or the three most recent issues, where fetching all rows would be a waste of time.
When the website can sort by the \texttt{ORDER BY} key through a binding, the engine requests that order from the website, and stops paging once enough rows have passed the \texttt{WHERE} clause of the read to fill its \texttt{LIMIT} and \texttt{OFFSET}, following the standard stopping rule of top-$k$ processing under sorted access~\cite{fagin2001optimal}.
For example, to find the cheapest product of the food category, the engine sorts the listing of the category by price and reads its first page, instead of all of its 499 pages.
This rule does not apply when the read groups, aggregates, or removes duplicates, since any unread row could then change the result.

\stitle{Incremental replay.}
To stop a read early, the engine has to know how many of the rows fetched so far pass the \texttt{WHERE} clause of the read.
This is straightforward when the website applies every condition of the read by itself, as with the category in the example above.
However, conditions unsupported by actions on the website are left as residual ones.
Under the materialization model, these conditions are examined by the local replay after a read has fetched all of its pages, so the \texttt{LIMIT} of such a read would not save a single page.
Therefore, the engine replays a read incrementally. Whenever a page arrives, it evaluates the \texttt{WHERE} clause of the read over the rows of this page, and counts the rows that pass towards the \texttt{LIMIT} and \texttt{OFFSET} of the read.
Since the pages arrive in the requested order, every row that is not fetched ranks after the rows that fill the bound, so the result is the same as that of a full read.

\section{Automatic Table Spec Generation}\label{sec:model:autogen}

As the table spec only states explicit facts that can be observed on the website, \sys{} is able to automatically generate the table spec in an offline exploration phase. An agent in this phase explores the website, writes the spec, and tests it, without a person in the loop and without seeing any task that the spec will later serve.

\begin{figure}[t]
  \centering
  \includegraphics[width=\linewidth]{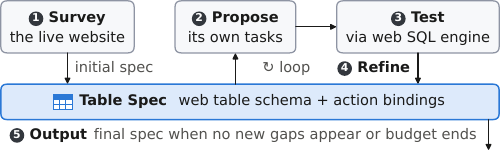}
  \caption{Workflow of the automatic table spec generation.}
  \Description{A diagram of the offline table spec generation with five numbered steps. Step 1, survey the live website, writes the initial table spec, which holds the web table schema and the action bindings. Then a loop: step 2, propose its own tasks; step 3, test them via the web SQL engine; step 4, refine the table spec; and back to step 2. Step 5 outputs the final table spec, when no new gaps appear or the budget ends.}
  \label{fig:builder}
  \floattrim
\end{figure}

\autoref{fig:builder} depicts the iteration workflow of this offline generation phase.
The agent, which we call the \emph{builder}, is a coding agent working in a sandbox whose network only reaches the website and the model API.
It is given a read-only copy of the web SQL engine, a template of the table spec, and a budget of time and model spend.
\circled{1} In the first iteration, we prompt the builder to survey the website, synthesize an initial web table schema describing the observed webpages, and bind SQL operations to the available actions on those pages.
This schema and its action bindings serve as the starting point of the table spec optimization.
\circled{2} Later iterations start with a batch of new tasks that the current spec has never been tested on.
Following Self-Instruct~\cite{wang2023selfinstruct}, we let the builder propose these tasks itself, around 100 in each iteration by default.
\circled{3} The self-proposed tasks are run against the web SQL engine.
The engine serves as the verifier: it rejects a malformed spec, exercises every binding against the live website, and requires a write to confirm its effect.
\circled{4} With observations from the self-proposed tasks, the builder further improves the spec by introducing missing tables or fixing errors in scripts. It is also prompted to double-check the previously generated tasks to avoid regressions.
\circled{5} The builder stops when new batches no longer reveal gaps, or when its budget ends.
On the six WebArena websites, the whole offline generation phase took around four hours per website.
However, this cost is paid only once; afterwards, the table spec serves an unlimited number of tasks on the website, with any model and without further exploration.

\stitle{Task overlap.}
Although the builder never sees the benchmark tasks, the tasks that it composes may overlap with them, either by coincidence or from what the model remembers of a public benchmark.
We compared the wording of the 1,490 tasks that the builder composed for the six websites with the benchmark tasks in WebArena and WebChoreArena.
Only 5 of the 1,344 benchmark tasks appeared with the same wording among them, and another 15 tasks (1.1\%) appeared with a nearly identical wording.

\section{Evaluation}
\label{sec:eval}

We compared \sys{} with the four families of web agents of Section~\ref{sec:background:action_space} in success rate, latency, and cost, to answer three questions:

\squishlist
\item \textit{How does \sys{} compare with existing web agent paradigms?}
\item \textit{Why does \sys{} outperform existing agent paradigms?}
\item \textit{How much does each component of \sys{} contribute?}
\squishend

\begin{figure*}[t]
  \centering
  \includegraphics[width=\textwidth]{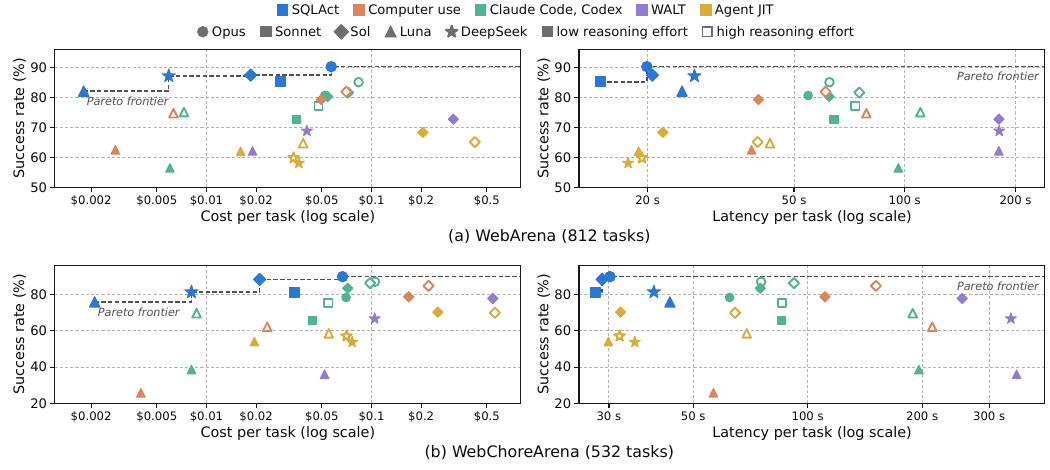}
  \floattrim
  \floattrim
  \caption{Success rate vs. cost (left) and latency (right) per task on (a) WebArena and (b) WebChoreArena.}
  \Description{Four scatter plots in two rows, WebArena in the first row and WebChoreArena in the second. In each row, the left plot shows the success rate of every configuration against its cost per task and the right plot against its latency per task, both on a logarithmic scale. Color marks the method, shape the model, and fill the reasoning effort. In all four plots the SQLAct configurations sit at the top left, and the Pareto frontier passes only through SQLAct configurations.}
  \label{fig:results}
  \floattrim
\end{figure*}

\begin{figure*}[t]
  \centering
  \includegraphics[width=\textwidth]{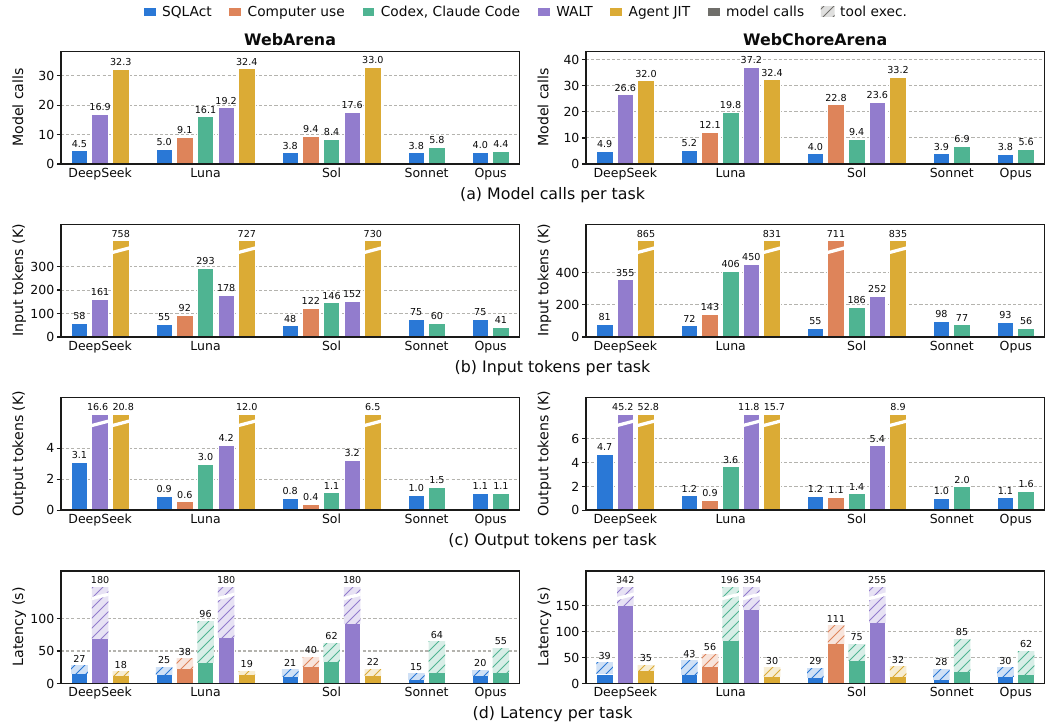}
  \floattrim
  \floattrim
  \caption{Statistics of different agents at low reasoning effort on WebArena (left) and WebChoreArena (right).}
  \Description{Eight bar charts in four rows, one row per measure with WebArena on the left and WebChoreArena on the right, showing per task the model calls, the input tokens, the output tokens, and the latency split into model time and tool execution, for SQLAct, computer use, Codex and Claude Code, WALT, and agent JIT compilation, grouped by model. SQLAct has few model calls, few tokens, and the lowest latency in almost every group; agent JIT compilation makes about 33 calls and reads the most tokens.}
  \label{fig:eval_breakdown}
  \floattrim
\end{figure*}

\subsection{Setup}
\label{sec:eval:setup}

\stitle{Benchmarks.}
We evaluated on 2 public benchmarks over self-hosted websites.
WebArena~\cite{zhou2024webarena} contains 812 tasks across 6 websites, including 48 tasks that span 2 websites.
The websites are shopping, its administration panel, GitLab, Reddit, OpenStreetMap, and Wikipedia.
WebChoreArena~\cite{miyai2026webchorearena} contains 532 tasks on the same websites except the map. Its tasks focus on more complex chores, such as collecting and aggregating data over many pages.
We corrected tasks with incorrect ground truth and evaluation checks. All methods were evaluated on the same corrected benchmarks.

\stitle{Baseline methods.}
We compared \sys{} with five agents:

\squishlist
\item \textit{OpenAI's computer use~\cite{openai2026computeruse}}: An industry-leading computer use agent released by OpenAI~\cite{openai}, which operates a browser through screenshots, clicks, and keystrokes.
\item \textit{Claude Code~\cite{anthropic2026claudecode} and Codex~\cite{openai2026codex}}: Frontier coding agents released by Anthropic~\cite{anthropic} and OpenAI~\cite{openai}. For every task, we ran them in a fresh sandbox with a shell and Python with Playwright and HTTP libraries, without memory of earlier tasks and with network access only to the benchmark's websites and the model's API. They chose freely how to inspect and operate the website.
\item \textit{WALT~\cite{prabhu2026walt}}: It adds functions extracted offline as tools at each step. We used its released WebArena tools on both benchmarks.
\item \textit{Agent JIT compilation~\cite{winston2026jit}}: It generates a program that completes the task in one shot. Its release provides 43 tools (27 for GitLab and 16 for Reddit), developed for 10 WebArena tasks, and with its 16 Reddit tools it solved only 26 of the 106 Reddit tasks. We therefore built a more comprehensive tool set for every website with the offline generation process of \sys{} (Section~\ref{sec:model:autogen}), prompting the builder to generate function tools instead of a table spec.
\squishend

\stitle{Models and platform.}
We ran \sys{} with five LLMs: Claude Opus 5.5~\cite{anthropic2026models} (Opus), Claude Sonnet 5.5~\cite{anthropic2026models} (Sonnet), GPT-6.1 Sol~\cite{openai2026models} (Sol), GPT-6 Luna~\cite{openai2026models} (Luna), and DeepSeek-V4.1-Flash~\cite{deepseek2026models} (DeepSeek), all at low reasoning effort.
We registered two semantic operators in \sys{}, \texttt{semantic\_like()} and \texttt{satisfy()}, both using DeepSeek.
For the baselines, we ran OpenAI's computer use and Codex with Sol and Luna, Claude Code with Opus and Sonnet, and WALT and Agent JIT with Sol, Luna, and DeepSeek.
We did not run WALT and Agent JIT with the Claude models, as these runs would be too expensive.
All baselines were run at both low and high reasoning effort, except WALT, which would take too long at high effort.
All experiments ran on a Linux~\cite{linux} server with 384\,GB memory and two Intel Xeon Gold 6230 20-core CPUs~\cite{intel2019xeon6230}, inside a Docker~\cite{merkel2014docker} container running Ubuntu 24.04~\cite{ubuntu2404}.

\stitle{Metrics.}
We report three metrics:
\squishlist
\item \textit{Success rate}: The share of tasks with a reward of 1.0 from the benchmarks' evaluators, which check an answer by exact or fuzzy matching, the URL of the final page, or the website's state after a change. Fuzzy matching used GPT-6.1 Sol for all methods.
\item \textit{Latency}: The wall-clock time of the agent from receiving a task until it returns, excluding site resets, sign-in, and grading.
\item \textit{Cost}: The dollar cost per task at the providers' list prices. We report the warm-start cost, which assumes that the task-independent prompt prefix of a method is already cached.
\squishend

\subsection{Success Rate, Latency, and Cost}
\label{sec:eval:e2e}

\autoref{fig:results} reports the success rate against cost and latency per task. \sys{} used one fixed table spec per website produced by the builder, for every model and task. Together, the specs contain 100 web tables, from 3 for Wikipedia to 38 for GitLab. Every system was given the same task text and a limit of 20 minutes per task.

\stitle{Success rate vs. cost.}
The left column of \autoref{fig:results} shows that \sys{} is Pareto-optimal across the entire range of both benchmarks.
\sys{} with Opus achieves the highest success rate, 90.3\% on WebArena and 89.8\% on WebChoreArena, while the strongest baseline, Claude Code with Opus at high effort, reaches 85.1\% and 87.0\% at 1.5$\times$ and 1.6$\times$ the cost.
With cheaper models, the difference in cost grows: \sys{} with DeepSeek reaches 87.2\% on WebArena, above every baseline with any model, at 1/14 of the strongest baseline's cost, and \sys{} with Sol reaches 88.3\% on WebChoreArena, again above every baseline, at 1/5 of the strongest baseline's cost.
With the same model, \sys{} achieves a higher success rate than every baseline, by at least 5 percentage points on WebArena and 2 points on WebChoreArena, and it is 1.05$\times$ to 27$\times$ cheaper.
Claude Code with Opus at low effort on WebArena is slightly cheaper than \sys{} with Opus (\$0.052 against \$0.057), but its success rate is 10 points lower.
Typically, a baseline at low effort costs less than at high effort, but its success rate can be up to 36 points lower.
WALT and Agent JIT cost 5.7$\times$ to 27$\times$ as much as \sys{} with the same model, since both make many model calls with long prompts.

\stitle{Success rate vs. latency.}
In the right column of \autoref{fig:results}, \sys{} is also Pareto-optimal across the entire range of both benchmarks.
Every configuration of \sys{} is faster than every configuration of computer use, Claude Code, Codex, and WALT, which take 38 to 180 seconds per task on WebArena and 57 to 354 seconds on WebChoreArena.
With the same model, \sys{} is 1.3$\times$ to 5$\times$ faster than computer use, Claude Code, and Codex, and 7$\times$ to 9$\times$ faster than WALT.
This is because computer use, Codex, and WALT still yield long trajectories, calling the LLM 8 to 37 times per task, and Claude Code, although it makes few calls, spends 58\% to 74\% of its time running scripts in a browser to explore the website (Section~\ref{sec:eval:scaling}).
In contrast, \sys{} makes only 4 to 5 model calls per task, regardless of how many pages the task touches, as one statement reads as many pages as it needs.
Moreover, the web SQL engine reads the website through direct requests and fetches only the pages that remain after pushdown and early termination (Section~\ref{sec:engine:opt}).
Agent JIT is as fast as \sys{}, at around 20 to 30 seconds per task at low effort, because it generates a one-shot program without further agent steps.
However, a program composed of function tools is limited to what these tools express, so its success rate is 18 to 29 points lower than that of \sys{} with the same model.
Hence, \sys{} is both faster and more accurate: with Opus, it is 2.5$\times$ to 3$\times$ faster than the strongest baseline on the two benchmarks.

\stitle{Summary.}
In all four panels of \autoref{fig:results}, \sys{} forms the new Pareto frontier, while the baselines trade one metric for another.
Grouped by website, \sys{} also achieves the highest success rate on all five websites and the cross-site tasks, and forms the Pareto frontier in both cost and latency on 4 of these 6 groups.
On Reddit and the shopping website, Agent JIT also lies on the latency frontier, 2 to 3 seconds faster than \sys{}, and on Reddit, Codex with Luna lies on the cost frontier, but all at a lower success rate.
We attribute these results to two properties of SQL as the action space.
First, a task takes only a few SQL statements whose intermediate data stays in the web SQL engine, so it consumes few tokens (Section~\ref{sec:eval:scaling}).
Second, the model only writes SQL statements over a compact schema, and the engine does what weaker models do worse, e.g., finding an access path and combining data from many pages.
The success rate of \sys{} is therefore much less sensitive to the model.
With Luna, \sys{} still reaches 82.1\% and 75.9\%, whereas Codex and computer use with Luna at low effort drop to 38.7\% and 25.9\% on WebChoreArena.
Hence, \sys{} needs neither an expensive model nor high reasoning effort to exceed the strongest baseline.

\subsection{Breakdown Analysis}
\label{sec:eval:scaling}

\begin{table}[t]
  \caption{Ablation study of \sys{} with DeepSeek. Each row adds one component. Requests are \# of HTTP requests.}
  \label{tab:ablation}
  \small
  \setlength{\tabcolsep}{4pt}
  \begin{tabular}{@{}lrrrr@{}}
    \toprule
    Configuration         & Success (\%) & Requests & Latency (s) & Cost (\$) \\
    \midrule
    \multicolumn{5}{@{}l}{\emph{WebArena (812 tasks)}}                        \\
    Naive                 & 69.5         & 136.5    & 101.4       & 0.0057    \\
    + Predicate pushdown  & 73.6         & 24.7     & 37.2        & 0.0094    \\
    + Order pushdown      & 73.6         & 23.9     & 36.7        & 0.0095    \\
    + Incremental replay  & 73.6         & 11.2     & 17.7        & 0.0062    \\
    + Agent loop (SQLAct) & 87.2         & 13.4     & 26.8        & 0.0059    \\
    \midrule
    \multicolumn{5}{@{}l}{\emph{WebChoreArena (532 tasks)}}                   \\
    Naive                 & 54.7         & 320.3    & 222.6       & 0.0066    \\
    + Predicate pushdown  & 67.5         & 43.5     & 58.6        & 0.0077    \\
    + Order pushdown      & 67.5         & 42.8     & 58.2        & 0.0077    \\
    + Incremental replay  & 67.5         & 25.9     & 28.3        & 0.0075    \\
    + Agent loop (SQLAct) & 81.4         & 31.9     & 39.4        & 0.0081    \\
    \bottomrule
  \end{tabular}
  \floattrim
\end{table}

\stitle{Model calls.}
\autoref{fig:eval_breakdown}(a) shows that \sys{} makes the fewest model calls per task on both benchmarks.
With the same model, the baselines make 1.1$\times$ to 9$\times$ as many calls.
From WebArena to the longer tasks of WebChoreArena, the calls of \sys{} grow by at most 9\%, whereas those of the baselines grow by up to 2.4$\times$.
This demonstrates the \textit{succinctness} of SQL as the action space over websites.
The function tools of WALT and Agent JIT are also succinct but generalize poorly: WALT falls back to basic UI actions in 78\% to 96\% of the tasks, and Agent JIT generates 32 candidate programs.

\stitle{Input and output tokens.}
\autoref{fig:eval_breakdown}(b) and~(c) show that \sys{} consumes few input and output tokens with all five models.
Its input tokens are few because it makes few model calls, and a SQL statement returns only its result table, while the intermediate data stays in the web SQL engine.
In contrast, the baselines have long trajectories and receive raw webpages at every step, or, like Agent JIT, select among many candidate programs.
For example, from WebArena to WebChoreArena, the input tokens of \sys{} grow by only 15\% to 39\%, whereas those of computer use grow by up to 5.8$\times$.
Moreover, the instructions and the table spec are the same for every task on a website, so the model provider caches them, which further lowers the cost in \autoref{fig:results}.
\sys{} also has few output tokens because a SQL statement is short and easy to reason about, whereas generating correct code or programs takes more reasoning tokens.
Computer use also has few output tokens, as each step outputs only a simple action, such as a click or a text entry.

\stitle{Latency breakdown.}
\autoref{fig:eval_breakdown}(d) splits the latency of a task into model calls and tool execution.
The model time of \sys{} is short because its trajectory is short and a SQL statement over the table spec is easy to reason about.
\sys{} is also faster in tool execution, e.g., fetching pages and processing data, since the web SQL engine enables us to apply principled query optimizations, such as predicate and order pushdown.
In contrast, Codex and WALT spend 29 to 211 seconds running unoptimized code and tools.

\subsection{Ablation Study}
\label{sec:eval:ablation}

To measure the contribution of each component of Sections~\ref{sec:paradigm} and~\ref{sec:engine}, \autoref{tab:ablation} adds them one at a time to a naive execution.
\emph{Naive} generates a single SQL statement for each task and fetches the whole web table for every read, without any query optimization.
This results in a low success rate and a long latency, because it reads all webpages of a table, as its large number of HTTP requests shows.
For example, it requests over 2,800 pages for the \texttt{products} table of the shopping website, which cannot finish within the 20-minute limit.
Its cost is the lowest because such reads time out before the local replay evaluates the SQL clauses, which contain the semantic operators.
\emph{Predicate pushdown} raises the success rate considerably, and cuts the HTTP requests by about 85\% and the latency by about 70\%, as a read now fetches only the listing of a filter that the website applies, e.g., a search term or a category, instead of the whole web table.
\emph{Order pushdown} alone changes little, as a read can stop early only once the desired number of rows has passed the local replay.
\emph{Incremental replay} evaluates the remaining clauses page by page, so that a read stops as soon as the rows of the fetched pages fill its \texttt{LIMIT}.
This cuts the requests by another 40\% to 53\%, halves the latency, and reduces the cost.
Finally, the \emph{agent loop} contributes the largest gain in success rate, 14 points on both benchmarks, at 9 to 11 more seconds per task.
This is because a single statement is written before the agent has seen any data of the website, whereas in the loop, the agent corrects a statement after seeing its result and extends it with further statements.
Overall, the success rate of \sys{} comes mainly from the agent loop, and its efficiency from the optimizations of the web SQL engine.

\subsection{Effect of the SQL Abstraction}
\label{sec:eval:functions}

\begin{table}[t]
  \caption{Effect of giving Codex the table specs of \sys{} as Python functions, with Sol at low effort.}
  \label{tab:functions}
  \small
  \setlength{\tabcolsep}{4pt}
  \begin{tabular}{@{}lrrr@{}}
    \toprule
    Configuration     & Success (\%) & Latency (s) & Cost (\$) \\
    \midrule
    \multicolumn{4}{@{}l}{\emph{WebArena (812 tasks)}}         \\
    Codex             & 80.3         & 62.3        & 0.0542    \\
    Codex + functions & 83.1         & 33.8        & 0.0363    \\
    \sys{}            & 87.4         & 20.6        & 0.0185    \\
    \midrule
    \multicolumn{4}{@{}l}{\emph{WebChoreArena (532 tasks)}}    \\
    Codex             & 83.5         & 75.0        & 0.0717    \\
    Codex + functions & 86.1         & 41.8        & 0.0432    \\
    \sys{}            & 88.3         & 28.8        & 0.0210    \\
    \bottomrule
  \end{tabular}
  \floattrim
\end{table}

To test whether the advantage of \sys{} comes from SQL or from the website knowledge in its table specs, we gave Codex the same table specs in the form of Python functions.
A deterministic generator turns each web table into a read function, whose keyword arguments are the filters of the table, and each \texttt{INSERT}, \texttt{UPDATE}, and \texttt{DELETE} operation into a write function.
Codex can combine these functions freely, but without SQL and the web SQL engine, it must decide itself which pages to read, when to stop, and how to combine the results.
As \autoref{tab:functions} shows, the functions make Codex 1.8$\times$ faster and 33\% to 40\% cheaper, as it no longer explores the website, and raise its success rate by about 3 points.
However, \sys{} is still 2 to 4 points more accurate, 1.5$\times$ to 1.6$\times$ faster, and 2$\times$ cheaper, because Codex still makes 6 to 7 model calls per task and receives every intermediate result in its context.
The results suggest that both parts matter: the table spec provides structured knowledge of the website, and SQL further abstracts away the execution details that distract the agent and degrade its performance.

\subsection{Streaming Spec Self-refinement}
\label{sec:eval:failures}

\begin{figure}[t]
  \centering
  \includegraphics[width=\linewidth]{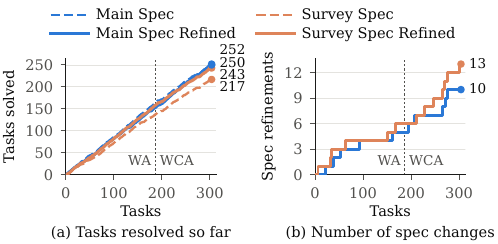}
  \floattrim
  \floattrim
  \caption{Streaming table spec self-refinement over WebArena (WA) and then WebChoreArena (WCA) tasks.}
  \Description{Two line charts of the same size, side by side, over the number of tasks served, from 0 to 304, each with a dotted vertical line at task 187 that has WA (WebArena) on its left and WCA (WebChoreArena) on its right. Chart (a), tasks solved so far with spec unchanged (dashed) and refined during the stream (solid), has four lines: the main spec ends at 250, the refined main spec at 252, the survey spec at 217, and the refined survey spec at 243. Chart (b), number of changes to the table spec, rises in steps over the whole stream to 10 for the main spec and 13 for the survey spec.}
  \label{fig:streaming}
  \floattrim
\end{figure}

\autoref{fig:streaming} further studies how a table spec is refined while it serves a stream of tasks (Section~\ref{sec:paradigm}).
We started from two table specs: the \emph{main spec} used in the main experiments above, and a \emph{survey spec}, which the builder wrote in a single survey of the website without later rounds of refinement.
We served the 304 shopping tasks to \sys{} with DeepSeek as a stream, first those of WebArena and then those of WebChoreArena, each in random order.
When a task failed, the builder of Section~\ref{sec:model:autogen}, running Opus at high effort, decided whether to refine the table spec, e.g., for a missing column or an incorrect action binding.
\autoref{fig:streaming}(a) counts first attempts only, that is, a failed task is not rerun after the refinement.
The refined survey spec solves 26 more tasks than the unchanged one and reaches a success rate comparable to that of the main spec.
As these gains are on later tasks that the builder had not seen when the spec was improved, they suggest that the refinement can actually improve the table spec itself instead of fitting it to the task that failed.
Meanwhile, the refined main spec performs on par with its unchanged version.
The difference is small because the main spec already captures the website comprehensively through the offline generation phase.
Moreover, \autoref{fig:streaming}(b) shows that the survey spec received more refinement steps than the main spec for most of the stream.
This also validates that our offline phase yields a generally more comprehensive table spec than its starting one.

\section{Related Work}
\label{sec:related}

\stitle{Web agents.}
A basic web agent follows a ReAct loop~\cite{yao2023react} over UI actions (Section~\ref{sec:background:agents}), and later work has improved it along four dimensions.
(i) \textit{Observation}: AgentOccam~\cite{yang2025agentoccam} trims the page rendering and the list of actions to what an LLM handles well.
(ii) \textit{Planning}: WebPilot~\cite{zhang2025webpilot} explores alternative action sequences with Monte Carlo tree search and backs out of dead ends.
(iii) \textit{Memory}: Agent Workflow Memory~\cite{wang2025awm} reuses routines extracted from past trajectories, Learn-by-interact~\cite{su2025learnbyinteract} synthesizes trajectories as demonstrations, and ColorBrowserAgent~\cite{wang2026colorbrowseragent} consults tips from human experts.
(iv) \textit{Action}: coding agents~\cite{wang2024codeact, anthropic2026claudecode, openai2026codex}, tool agents~\cite{song2025beyond, wang2025asi, zheng2025skillweaver, prabhu2026walt}, and compiled programs~\cite{winston2026jit, chen2026autorpa, piet2026compile} replace UI actions with code, site-specific tools, and whole-task programs (Section~\ref{sec:background:action_space}).
In contrast, \sys{} takes a declarative SQL statement as its action, instead of an operation on the website's interface.

\stitle{Querying the web as a database.}
Viewing the web as a database has been studied for nearly three decades.
WebSQL~\cite{mendelzon1997websql} and WSQ/DSQ~\cite{goldman2000wsq} query documents, hyperlinks, and search results as virtual relations.
Mediator systems~\cite{levy1996manifold, garciamolina1997tsimmis, haas1997garlic} and YQL~\cite{yahoo2009yql} answer queries over autonomous sources through source descriptions of what each source can evaluate, e.g., binding patterns~\cite{rajaraman1995binding, florescu1999limited}, and other systems assemble tables from webpages~\cite{kushmerick1997wrapper, crescenzi2001roadrunner, cafarella2008webtables, hu2026sodium, huang2026web2bigtable}.
\sys{} inherits the mediator model, as its table spec is a source description and its local replay compensates for what a website cannot evaluate.
But its reads span many webpages and its writes are multi-step interactions with the website (Section~\ref{sec:intro}), and the builder generates the table spec and the agent translates a task into SQL, whereas earlier source descriptions and queries were written by people~\cite{levy1996manifold, garciamolina1997tsimmis, haas1997garlic, roth1997wrap, yahoo2009yql, halevy2006teenage, madhavan2007paygo}.

\stitle{LLMs and SQL.}
Translating a question in natural language into SQL over a given database is well studied~\cite{yu2018spider, li2023bird, pourreza2023dinsql, gao2024dailsql, lei2025spider2}, and \sys{} benefits from how well current LLMs do it.
In web agents, however, the database does not exist: the schema has to be built from the website and a statement is executed through requests to live webpages, so the difficulty moves from writing a query to executing it.
Semantic operators~\cite{patel2025semantic, liu2025palimpzest, shankar2025docetl} extend declarative queries with operators that a model evaluates, such as a filter stated in natural language.
The two semantic operators of \sys{} are of this kind, and the web SQL engine evaluates them in the local replay over the rows fetched from the website.

\section{Conclusion}
\label{sec:conclusion}

This paper presents \sys{}, a web agent paradigm whose action space is SQL.
Our key insight is that many websites are backed by databases, so the tasks on them are representable as SQL statements.
\sys{} models a website as virtual web tables through an automatically generated table spec, and its agent works in a loop of SQL statements that a web SQL engine executes on the live website with classic query optimizations.
On all 1,344 tasks of WebArena and WebChoreArena with five LLMs, \sys{} achieves the highest success rate with each model on both benchmarks, and forms a new Pareto frontier of success rate, cost, and latency.
By placing a SQL engine between the agent and the website, \sys{} also opens the door to further query processing techniques, such as other execution models, which we leave for future work.

\bibliographystyle{ACM-Reference-Format}
\bibliography{sample,references}

\end{document}